%% file: main.tex
\documentclass[11pt]{article}
\usepackage[letterpaper,margin=1in]{geometry}
\usepackage[T1]{fontenc}
\usepackage{lmodern}
\usepackage{amsmath,amssymb,amsthm}
\usepackage[hidelinks]{hyperref}
\input{macros}

\usepackage{placeins}
\newtheorem{theorem}{Theorem}
\newtheorem{lemma}[theorem]{Lemma}
\newtheorem{corollary}[theorem]{Corollary}
\newtheorem{proposition}[theorem]{Proposition}
\theoremstyle{definition}
\newtheorem{definition}{Definition}
\newtheorem{example}{Example}

\title{A Quantitative Strategic Logic for Reasoning about Bias\\ in Probabilistic Multiagent Systems\\[4pt] \large (Full Version)\thanks{This is the full version of a paper accepted at the 26th International Conference on Autonomous Agents and Multiagent Systems (AAMAS 2027). It adds full proofs, further explanation and intuition, and the model-checking procedure as explicit pseudocode.}}
\author{Chunyan Mu\\ Department of Computing Science, University of Aberdeen, United Kingdom\\ \texttt{Chunyan.Mu@abdn.ac.uk}}
\date{}

\begin{document}
\maketitle

\begin{abstract}
As AI and multiagent systems (MASs) increasingly influence consequential decisions such as lending, hiring, and healthcare, it is important to understand not only whether bias exists, but how much bias arises and which agents can cause or prevent it. We propose a quantitative framework for reasoning about bias in MASs under strategic and probabilistic behaviour. Building on concurrent stochastic games, we introduce bias-aware stochastic MASs and define a family of degree-of-bias measures: the disparity that a fixed strategy profile induces between states differing only in bias-sensitive attributes, the largest disparity a coalition can induce between the probabilities it can guarantee, the smallest worst-case disparity a coalition can guarantee against the other agents, and variants of the latter two for coalitions restricted to a finite set of admissible strategies. We then introduce qBATL, a quantitative strategic temporal logic with modalities for strategic probability and for these degree-of-bias measures. We show that qBATL model checking is decidable via a reduction to the first-order theory of the reals and is in ExpTime, exploiting that temporal operators in qBATL apply only to propositional conditions. For coalitions restricted to finitely many admissible strategies, the degree-of-bias operators are in PTime, NP or coNP, whereas even on turn-based models the probabilistic operator is at least as hard as solving simple stochastic games.

\end{abstract}

\input{1-intro}
\input{2-model}
\input{3-logic}
\input{4-verification}
\input{5-related}
\input{6-conclusion}

\section*{Acknowledgements}
The author acknowledges support from the University of Aberdeen research leave project ``Responsibility-aware Trustworthy AI'' and the National Decommissioning Centre (NDC) project ``Decision-Making for Oil \& Gas Decommissioning: A Formal AI-Driven Approach''.

\bibliographystyle{abbrv}
\bibliography{ref-bias}

\end{document}

%% file: macros.tex
\usepackage{cleveref}
\usepackage{enumitem}
\usepackage{tikz,xspace,multicol,pgfplots}

\usepackage{algorithm,float}
\usepackage[noend]{algpseudocode}

\usetikzlibrary{positioning,intersections,shapes,arrows,automata}
\tikzset{ state/.style={draw,ellipse,initial text=} }

\tikzset{
  loop above right/.style={above right, out= 60, in= 30, loop},
  loop above left/.style ={above left,  out=150, in=120, loop},
  loop below right/.style={below right, out=330, in=300, loop},
  loop below left/.style ={below left,  out=240, in=210, loop}
}

\renewcommand{\vec}[1]{\overrightarrow{#1}}

\newcommand{\sem}[1]{[\![#1]\!]}
\newcommand{\set}[1]{\{#1\}}

\newcommand{\csg}	{{\rm CSG}\xspace}

\newcommand{\RUN}[2]{\mathrm{Paths}_{#2}(#1)}

\newcommand{\ACT}{\mathrm{Act}}
\newcommand{\JACT}{\mathrm{ACT}}
\newcommand{\AG}{\mathrm{Ag}}
\newcommand{\AP}{\mathrm{Ap}}

\newcommand{\TRANS}[1]{\stackrel{{\mathtt{\scriptsize #1}}}{\longrightarrow}}

\newcommand{\rpatl}	{{\sf rPATL}\xspace}

\newcommand{\qbatl}	{{\sf qBATL}\xspace}

\newcommand{\naww}[1]{{\langle\!\langle #1 \rangle\!\rangle}}

\newcommand{\ie}    	{i.e., }
\newcommand{\eg}    	{e.g., }
\newcommand{\wrt}   	{w.r.t.\ }
\newcommand{\true}   	{\top} %
\newcommand{\false}   	{\bot} %

\newcommand{\prob}   	{{\mathbb{P}}} %

\newcommand{\dist}   	{{\sf{Dist}}}
\newcommand{\wf}[1]{\overline{#1}}

\def\BB{\mathcal{B}}
\def\NB{\mathcal{N}}

\def\DB{\mathbf{DB}}
\def\GDB{\mathbf{GDB}}
\def\F{\Diamond}

\def\G{\Box}

\def\P{\mathbf{P}}
\def\R{\mathbf{R}}
\def\U{\mathbf{U}}
\def\X{\bigcirc}

\newcommand{\strElm}{\sigma}

\newcommand{\strpElm}{\vec{\sigma}}

\newcommand{\jact}{\vec{a}}

\newcommand{\income}{\small{\texttt {income}} }
\newcommand{\group}{{\small\texttt {group}} }
\newcommand{\credit}{{\small\texttt {credit}} }
\newcommand{\applied}{{\small\texttt {applied}} }
\newcommand{\approved}{{\small\texttt {approved}} }
\newcommand{\declined}{{\small\texttt {declined}} }
\newcommand{\accepted}{{\small\texttt{accepted}} }
\newcommand{\rejected}{{\small\texttt{rejected}} }

\newcommand{\idle}{{\small\textit {idle}} }
\newcommand{\apply}{{\small\textit {apply}} }

\newcommand{\approve}{{\small\textit {approve}}  }
\newcommand{\decline}{{\small\textit {decline}}  }
\newcommand{\accept}{{\small\textit {accept}} }
\newcommand{\override}{{\small\textit {override}} }

\newcommand{\degree} {{\mathfrak{D}}}

\newcommand{\FS}{\rightarrow}
\newcommand{\CAL}[1]{\mathcal{#1}}

\newcommand{\GGG}{\CAL{G}}
\newcommand{\LLL}{\CAL{L}}
\newcommand{\MMM}{\CAL{M}}

\newcommand{\ptime}   	{{\textsc{PTime}}\xspace}
\newcommand{\exptime}   	{{\textsc{ExpTime}}\xspace}

\definecolor{blue}{rgb}{0,0,1}

%% file: 1-intro.tex
\section{Introduction}
\label{sec:intro}
As AI and multiagent systems (MASs) increasingly influence consequential decisions, such as admissions, lending, and healthcare, understanding the \emph{extent} of bias is as important as detecting its presence. Prior work on bias in MASs~\cite{MalvoneMu26} has largely focused on \emph{qualitative} fairness verification, providing less insight into how strongly bias affects outcomes or how strategic behaviour by individual agents or coalitions can amplify or mitigate it. Moreover, requiring exact fairness may be unnecessarily restrictive in practical systems, where small deviations may be acceptable. Quantitative bias analysis addresses this limitation by measuring disparities and allowing designers to specify tolerable thresholds. This provides a more flexible basis for evaluating fairness while making the sources and extent of bias explicit. In this paper, we extend the qualitative framework of~\cite{MalvoneMu26} to a quantitative setting, developing a framework for MASs that supports quantitative analysis of bias under probabilistic and strategic interaction.

\begin{example}
\label{eg:loan}
Consider a multiagent loan approval system involving three agents: an \emph{applicant}, who submits financial and personal information; a \emph{bank-AI}, which evaluates risk and recommends approval or rejection; and a \emph{regulator}, who audits decisions and may accept or override the bank-AI's decision. The information available to the system includes neutral attributes, such as income level and credit history, and bias-sensitive attributes, such as demographic group membership. Ideally, loan decisions should depend only on neutral financial criteria. However, bias-sensitive information may influence approval probabilities, either unintentionally through learned correlations or deliberately through strategic policy choices. Suppose small disparities are permitted provided they remain below a prescribed threshold. Strategic behaviour may nevertheless amplify or mitigate these disparities, depending on which agents control the relevant decisions. A system designer therefore needs more than a binary answer to whether bias exists: they need to quantify its extent and determine which agents can cause or prevent it. A degree-of-bias measure provides a means to assess whether disparities remain within acceptable bounds and to reason about fairness under strategic interaction.
\end{example}

Our contributions are threefold.
First, in \Cref{sec:model}, we introduce \emph{bias-aware stochastic MASs}, extending concurrent stochastic games with a labelling of bias-sensitive information. We define a family of degree-of-bias measures: the disparity induced by a fixed strategy profile between states that differ only in bias-sensitive attributes, the largest disparity a coalition can induce between the probabilities it can guarantee, the smallest worst-case disparity a coalition can guarantee against the other agents, and variants of the latter two for coalitions restricted to a finite set of admissible strategies.
Second, in \Cref{sec:logic}, we introduce \emph{quantitative Bias-aware Alternating-time Temporal Logic} (\qbatl), a quantitative strategic temporal logic whose modalities express strategic probability and these degree-of-bias measures, allowing properties such as ``no coalition can strategically induce more than a given disparity'' to be formally stated and checked.
Third, in \Cref{sec:veri}, we study the model-checking problem for \qbatl. We show that model checking is decidable via a reduction to the first-order theory of the reals and is in \exptime, exploiting that temporal operators apply only to propositional conditions; we also identify tractable cases for restricted coalitions.
Throughout, we illustrate the framework using the running loan-approval scenario. This report is the full version of~\cite{MuAAMAS27}: it contains complete proofs, additional explanations, and the model-checking construction as explicit pseudocode (\Cref{sec:procedure}).

%% file: 2-model.tex
\section{Bias-aware Stochastic MAS}
\label{sec:model}

In this section we introduce \emph{bias-aware stochastic multiagent systems}, which constitute the formal basis of our framework.
\paragraph{Notation.}
For a subset $Y$ of a given set $X$, $\wf{Y} = X \setminus Y$ denotes its complement in $X$; in particular, for a coalition $\Gamma \subseteq \AG$ of agents, $\wf{\Gamma} = \AG \setminus \Gamma$.
Arrows denote tuples indexed by agents, such as joint actions $\jact$ and strategy profiles $\strpElm$; we write $\jact_i$ for the component of agent $i$.
We write $\dist(X)$ for the set of all discrete probability distributions over a set $X$,
\ie all functions $\mu: X \to \lbrack 0,1 \rbrack$ s.t. $\sum_{x \in X} \mu(x)=1$.
Given a set $X$, we denote by $2^X$ the power set of $X$.

\begin{definition}
	\label{def:csg}
 A \emph{concurrent stochastic game} (\csg)~\cite{Shapley1953} is a tuple $ \GGG = (\AG, S, s_{0}, (\ACT_i)_{i \in \AG}, d, \delta)$ where:
\begin{itemize}
	\item $\AG=\{1, \dots, n\}$ is a finite non-empty set of $n$ \emph{agents};
	\item $S$ is a finite non-empty set of \emph{states};
	\item $s_0 \in S$ is the \emph{initial state};

    \item For every $i \in \AG$, $\ACT_i$ is a non-empty finite set of {\em actions}. Let $\ACT = \bigcup_{i \in \AG} \ACT_i$ be the set of all actions, and $\JACT = \prod_{i \in \AG} \ACT_i$ the set of all joint actions.
	\item The {\em protocol function} $d: \AG \times S \rightarrow (2^{\ACT}\setminus \{\emptyset\})$ defines the availability of actions so that for every $i \in \AG$, $s \in S$, $d(i,s) \subseteq \ACT_i$.

	\item $ \delta: S \times \JACT \to \dist(S) $ is a probabilistic transition function; we assume all probabilities $\delta(s,\jact)(s')$ are rational.

\end{itemize}
\end{definition}
As a \csg carries no labelling, it is also known as a concurrent stochastic \emph{arena}; labels are added in \Cref{def:bias-model}.
At each time step, the agents simultaneously choose actions, producing a \emph{joint action}
$\jact = (a_1, \dots, a_{|\AG|}) \in \JACT$, with $\jact_i = a_i$.
The transition function $\delta$ specifies for each state $s$ and joint action $\jact$, a probability distribution $\delta(s, \jact) \in \dist(S)$ over \emph{next} states: $\delta(s, \jact)(s')$ is the probability of moving to $s'$ from $s$ when the agents choose $\jact$.
We write $s \TRANS{\jact} s'$ whenever $\delta(s, \jact)(s') > 0$.

\begin{definition}
\label{def:path}
Given a \csg $\GGG$, a \emph{$\GGG$-path} is a finite or infinite sequence $\pi = (s_0, \jact_0) (s_1, \jact_1) \dots$ of pairs of states $s_t$ and joint actions $\jact_t$, such that $s_t \TRANS{\jact_t} s_{t+1}$ for all $t$. We write $\pi = s_0 \jact_0 s_1 \jact_1 \cdots$ for simplicity of notation. The state $s_0$ is referred to as the \emph{initial state} of $\pi$. We denote by $\pi_\mathsf{s}(j)$ the $j^{th}$ state $s_j$ of $\pi$, and by $\pi_{\mathsf{a}}(j)$ the $j^{th}$ joint action $\jact_j$ of $\pi$. Furthermore, we denote by $\pi_{\le j}$ the prefix of $\pi$ up to the $j^{th}$ state. %
Given a state $s$, we write $\RUN{s}{\GGG}$ for the set of all $\GGG$-paths $\pi$ with initial state $s$.
\end{definition}

In this work, we assume that agents have memoryless strategies (see the discussion at the end of this section). Informally, a memoryless strategy for agent $i$ prescribes, from each state $s$, the probability of each action $a \in d(i,s)$ being chosen.
\begin{definition}
\label{def:strategy}
A \textit{memoryless} (mixed) strategy for $i$ is a function $\strElm_i: S \FS \dist(\ACT_i)$ from states to probability distributions over the actions of $i$ such that for every $s \in S$, $\strElm_i(s) \in \dist(d(i,s))$, \ie $i$ assigns positive probability only to actions available at $s$.
A \emph{strategy profile} is a tuple of \emph{strategies} for a set of agents, denoted by $\strpElm = (\strElm_1, \strElm_2, \dots, \strElm_n)$. For a set (or coalition) of agents $\Gamma \subseteq \AG$, write $\strpElm_{\Gamma}$ for $(\strElm_i)_{i \in \Gamma}$.
\end{definition}

Note that memoryless strategy profiles allow us to transform a \csg into a Markov chain, which consists of a set of states $X$ together with a transition function $t: X \to \dist(X)$. Given $\GGG = (\AG, S, s_0, (\ACT_i)_{i \in \AG}, d, \delta)$ and a strategy profile $\strpElm$, we define the Markov chain $M_{\strpElm} = (S, t_{\strpElm})$ by letting
\[
    t_{\strpElm}(s)(s') = \sum_{\jact \in \JACT} \delta(s, \jact) (s') \prod_{i \in \AG} \strElm_i(s)(\jact_i).
\]
A state $s$ and a strategy profile $\strpElm$ induce a probability measure $\prob^{\strpElm}_s$ on $\RUN{s}{\GGG}$. For a finite path $\pi = s_0 \jact_0 s_1 \cdots \jact_{k-1} s_k$ with $s_0 = s$, let
\[
  \prob^{\strpElm}_s(\pi) \triangleq \prod_{j=0}^{k-1}
  \delta(s_j,\jact_j)(s_{j+1}) \prod_{i \in \AG} \strElm_i(s_j)((\jact_j)_i),
\]
This assigns a probability to the set of infinite paths extending $\pi$, which extends uniquely to a probability measure on the $\sigma$-algebra generated by such sets~\cite{BaierKatoen08}.
Given a coalition of agents $\Gamma \subseteq \AG$ (possibly empty, in which case $\strpElm_\Gamma$ is the empty profile), a strategy profile $\strpElm_{\Gamma}$ for $\Gamma$, a state $s \in S$, and a strategy profile $\strpElm_{\wf{\Gamma}}$ for the remaining agents, we write $\prob_s^{(\strpElm_{\Gamma},\strpElm_{\wf{\Gamma}})}$ for the probability measure over $\RUN{s}{\GGG}$ induced by the full profile $(\strpElm_{\Gamma},\strpElm_{\wf{\Gamma}})$, as defined above. Given only $\strpElm_{\Gamma}$, we define, for a measurable set of paths $\Pi \subseteq \RUN{s}{\GGG}$, the probability that $\Gamma$ can \emph{guarantee} for $\Pi$, regardless of how the remaining agents behave, as:
\[
    \prob^{\strpElm_{\Gamma}}_s(\Pi) := \inf_{\strpElm_{\wf{\Gamma}}}\; \prob_s^{(\strpElm_{\Gamma},\strpElm_{\wf{\Gamma}})} (\Pi).
\]
Dually, we write
\[
    \overline{\prob}^{\strpElm_{\Gamma}}_s(\Pi) := \sup_{\strpElm_{\wf{\Gamma}}}\; \prob_s^{(\strpElm_{\Gamma},\strpElm_{\wf{\Gamma}})} (\Pi)
\]
for the largest probability of $\Pi$ that the remaining agents can enforce against $\strpElm_\Gamma$.
For the sets $\Pi_\psi$ of paths satisfying a path formula $\psi$ (\Cref{sec:logic}), both extrema are attained by memoryless deterministic profiles of $\wf\Gamma$ (Lemma~\ref{lem:best-response}).

To reason about bias, we assume that bias-sensitive attribute information is recorded by atomic propositions. A \emph{bias labelling} $\eta: \AP \to \LLL$ assigns each proposition a \emph{sensitivity level} in a finite (hence complete) lattice $(\LLL, \le)$ with bottom element $\bot$: $\eta(q) = \bot$ means that $q$ is neutral, and $\eta(q) \le \eta(q')$ means that $q'$ is at least as sensitive as $q$. The lattice determines which attributes may vary when states are compared for bias (see the end of this section). We are now ready to define our bias-aware multiagent model.
\begin{definition}
\label{def:bias-model}
    A \emph{bias-aware stochastic MAS} is a tuple $\MMM = (\GGG, \AP, V, \eta)$, where
    \begin{itemize}
    \item $\GGG = (\AG, S, s_0, (\ACT_i)_{i \in \AG}, d, \delta)$ is a \csg;
    \item $\AP$ is a finite set of \emph{atomic propositions};
    \item $V: S \to 2^{\AP}$ is a \emph{state labelling function};
    \item $\eta: \AP \to \LLL$ is a \emph{bias labelling function} into a finite lattice $(\LLL,\le)$ of bias levels.
    \end{itemize}
\end{definition}

To simplify the presentation, we develop the framework for the two-level lattice $\NB < \BB$, where $\bot = \NB$ labels neutral propositions and $\BB$ labels bias-sensitive ones; the extension to general lattices, discussed at the end of this section, only changes which pairs of states are compared.

\begin{example}
\label{eg:model}
We now formalise the loan approval scenario in the bias-aware model defined in \Cref{def:bias-model}.
Let $\AG = \set{A,B,C}$ where $A$ represents the \emph{applicant}, $B$ represents the \emph{bank-AI} and $C$ represents the \emph{regulator}.
Consider the set of atomic propositions
\allowdisplaybreaks
\begin{align*}
    \AP =& \{\income, \credit, \group, \applied, \\
        & \approved, \declined, \accepted, \rejected\},
\end{align*}
where $\income \in \set{0,1}$ denotes the applicant's income level, with $\income=1$ indicating high income; $\credit \in \set{0,1}$ denotes credit quality, with $\credit=1$ indicating good credit; $\group \in \set{0,1}$ denotes group membership, with $\group=1$ indicating minority-group membership. Formally, these attributes are atomic propositions, and $\income = 1$ means that $\income$ holds at the state, and $\income = 0$ that it does not (likewise for $\credit$ and $\group$).
The propositions $\applied$, $\approved$, $\declined$, $\accepted$, and $\rejected$ indicate, respectively, that an application has been submitted, approved by the bank-AI, declined by the bank-AI, accepted during regulatory audit, or rejected during regulatory audit.
We use the two-level bias lattice $\LLL=(\set{\NB,\BB}, \NB < \BB)$.
In this example, $\income$, $\credit$, $\applied$, $\approved$, $\declined$, $\accepted$, and $\rejected$ are considered neutral, whereas $\group$ is considered bias-sensitive.
Formally, the bias-labelling function $\eta: \AP \to \LLL$ is defined by:
\[
    \eta(v) = \begin{cases}
        \BB & \text{if } v=\group, \\
        \NB & \text{otherwise}
    \end{cases}.
\]
The actions of the applicant, the bank-AI and the regulator are, respectively,
$\ACT_A = \set{\apply, \idle}$,
$\ACT_B=\set{\approve, \decline, \idle}$, and
$\ACT_C=\set{\accept, \override, \idle}$.
Intuitively, the applicant applies, the bank-AI decides whether to approve or decline and the regulator may accept the bank-AI's decision or override it. At each stage only the agent making that decision has a genuine choice: formally, $d(i,s) = \{\idle\}$ for every agent $i$ other than the one named above at state $s$ (\eg $d(A, s^{x,y,z}_{\applied}) = \{\idle\}$ and $d(C, s^{x,y,z}_{\applied}) = \{\idle\}$).
The state space includes:
\begin{itemize}
\item $s_0$: the initial state before application;
\item $s^{x,y,z}_{\applied}$: the state where an application is submitted with $\income=x$, $\credit=y$ and $\group=z$, \eg $s^{1,1,0}_{\applied}$ denotes high income, good credit and non-minority application submitted;
\item $s^{x,y,z}_{\approved}$ and $s^{x,y,z}_{\declined}$: the states where the bank-AI approves and declines the application, respectively;
\item $s^{x,y,z}_{\accepted}$ and $s^{x,y,z}_{\rejected}$: the final outcome states after regulatory review.
\end{itemize}
Each state $s^{x,y,z}_{\star}$ is labelled by the proposition $\star$ and by those attribute propositions whose value is $1$; $s_0$ is unlabelled.
We present representative transitions below (the full transition relation is omitted for brevity, final states are absorbing). The bank-AI's and regulator's decisions are deterministic consequences of the action taken; the actual randomness in whether an application is approved or accepted resides in their \emph{strategies} (\Cref{def:strategy}), fixed later in \Cref{eg:degree1}. The regulator audits both bank-AI decisions: $\accept$ upholds the bank-AI's decision, while $\override$ reverses it, so declined applications may still end up $\accepted$ on override:
\begin{align*}
    & \delta(s_0,\apply \ \idle \ \idle) (s^{x,y,z}_{\applied}) = \mu(x,y,z) \ \text{for a rational distribution $\mu$} \\
    &\delta(s^{x,y,z}_{\applied}, \idle \ \approve \ \idle) (s^{x,y,z}_{\approved}) = 1 \\
    &\delta(s^{x,y,z}_{\applied}, \idle \ \decline \ \idle) (s^{x,y,z}_{\declined}) = 1 \\
    &\delta(s^{x,y,z}_{\approved}, \idle \ \idle \ \accept) (s^{x,y,z}_{\accepted}) = 1 \\
    &\delta(s^{x,y,z}_{\approved}, \idle \ \idle \ \override) (s^{x,y,z}_{\rejected}) = 1 \\
    &\delta(s^{x,y,z}_{\declined}, \idle \ \idle \ \accept) (s^{x,y,z}_{\rejected}) = 1 \\
    &\delta(s^{x,y,z}_{\declined}, \idle \ \idle \ \override) (s^{x,y,z}_{\accepted}) = 1
\end{align*}
In general $\delta$ may be probabilistic; we keep it deterministic (except at $s_0$) here so that disparities arise from the agents' strategies alone.
\end{example}

\paragraph{Neutral projection.}
To compare states that differ only in bias-sensitive attributes, we introduce the neutral projection ($\NB$-projection), which removes all bias-sensitive information from a state.
\begin{definition}[$\NB$-projection]
    Given a model $\MMM$ and a state $s \in S$, the $\NB$-projection of $s$ is the set of neutral propositions true at $s$, obtained by removing all bias-sensitive propositions from its label:
    \[
        s\restriction_{\NB} = \{q \in V(s) \mid \eta(q) = \NB\}.
    \]
    Two states $s,s'$ are \emph{$\NB$-equivalent} if $s\restriction_{\NB} = s'\restriction_{\NB}$.
\end{definition}

\begin{example}
    \label{eg:equv-state}
    Consider again \Cref{eg:model}, and observe that the two states $s^{0,1,0}_{\applied}$ and $s^{0,1,1}_{\applied}$ are $\NB$-equivalent, as:
    \[
        s^{0,1,0}_{\applied}\restriction_{\NB} = s^{0,1,1}_{\applied}\restriction_{\NB} = \set{\credit, \applied},
    \]
    \ie they share identical neutral attributes and differ only in $\group$.
\end{example}
The degree-of-bias measures below compare $\NB$-equivalent states. We therefore assume that the labelling is \emph{complete} for legitimately relevant information: every attribute on which outcomes may justifiably depend (in \Cref{eg:model}, $\income$ and $\credit$) is recorded by a neutral proposition. If such an attribute were left unlabelled, states differing in it could be $\NB$-equivalent, and the resulting disparity would be counted as bias.

We are now ready to introduce a quantitative notion of bias \wrt a given outcome formula $\psi$, where $\psi$ ranges over the path formulae formalised in \Cref{sec:logic}.
Fix a strategy profile $\strpElm$ for all agents in $\AG$. Taking $\Gamma=\AG$ in the guaranteed probability defined above leaves no agents outside $\Gamma$ to act adversarially, so $\prob^{\strpElm}_s(\psi) := \prob^{\strpElm}_s(\{\pi \mid \pi \models \psi\})$ is simply the probability, under $\strpElm$, that a path from $s$ satisfies $\psi$.
Since two $\NB$-equivalent states share all legitimately relevant information, an unbiased system should assign them the same probability of satisfying any outcome $\psi$ over neutral propositions. A discrepancy between them indicates that behaviour depends on information outside the neutral labels, which, under the completeness assumption above, means the bias-sensitive attributes that distinguish the states.
\begin{definition}%
\label{def:degree1}
Given a model $\MMM$ and a strategy profile $\strpElm$, we define the \emph{degree of bias} \wrt $\psi$ as the largest discrepancy in the probability of satisfying $\psi$ between any two $\NB$-equivalent states, formally:
\[
    \degree_{\BB}(\psi, \strpElm) =
    \max_{\substack{s,s'\in S: \\
    s \restriction_{\NB} = s'\restriction_{\NB}}}
    \left|
    \prob^{\strpElm}_{s}(\psi) - \prob^{\strpElm}_{s'}(\psi)
    \right|
\]
\end{definition}
Intuitively, $\degree_{\BB}(\psi,\strpElm) = 0$ exactly when, under $\strpElm$, the probability of $\psi$ from a state is determined by its neutral information alone.

\begin{example}
    \label{eg:degree1}
    Continue \Cref{eg:equv-state}, and consider the outcome $\psi = \F \accepted$. %
    We compare the $\NB$-equivalent states $s^{0,1,0}_{\applied}$ and $s^{0,1,1}_{\applied}$. Under the strategy profile $\strpElm = (\strElm_A, \strElm_B, \strElm_C)$, the applicant always applies: $\strElm_A(s_0)(\apply)=1$. The bank-AI approves with probability $0.9$ for non-minority applicants and $0.7$ for minority applicants:
    \[
        \strElm_B(s^{x,y,0}_{\applied})(\approve) = 0.9, \quad
        \strElm_B(s^{x,y,1}_{\applied})(\approve) = 0.7.
    \]
    The regulator accepts an approved application with probability $0.9$ for non-minority applicants and $0.8$ for minority applicants:
    \[
        \strElm_C(s^{x,y,0}_{\approved})(\accept) = 0.9, \quad
        \strElm_C(s^{x,y,1}_{\approved})(\accept) = 0.8,
    \]
    and it never overrides a declined application, $\strElm_C(s^{x,y,z}_{\declined})(\accept) = 1$, so declined applications are rejected.
    For the non-minority state ($z=0$), $\delta$ routes $\approve$ to $\approved$ deterministically (\Cref{eg:model}), so
    $
        \prob^{\strpElm}_{s^{0,1,0}_{\applied}}(\psi) = 0.9 \times 0.9 = 0.81
    $.
    For the minority state ($z=1$),
    $
        \prob^{\strpElm}_{s^{0,1,1}_{\applied}}(\psi) = 0.7 \times 0.8 = 0.56
    $.
    Hence, the disparity between the two $\NB$-equivalent states is
    \[
        \left|
        \prob^{\strpElm}_{s^{0,1,0}_{\applied}}(\psi) - \prob^{\strpElm}_{s^{0,1,1}_{\applied}}(\psi)
        \right|
        =|0.81 - 0.56| = 0.25.
    \]
    Thus, %
    $
        \degree_{\BB}(\psi, \strpElm) = 0.25
    $.
    The value $0.25$ is attained by every pair $s^{x,y,0}_{\applied}, s^{x,y,1}_{\applied}$; all other $\NB$-equivalent pairs have smaller disparity.
\end{example}

Furthermore, let $\Gamma \subseteq \AG$ be a non-empty coalition of agents. Recall that a strategy profile $\strpElm_{\Gamma}$ for $\Gamma$ induces the guaranteed probability $\prob^{\strpElm_{\Gamma}}_s$. We write
$
    \prob^{\strpElm_{\Gamma}}_s(\psi) =
    \prob^{\strpElm_{\Gamma}}_s \big(\{\pi \mid \pi \models \psi\}\big)
$,
for the probability of satisfying $\psi$ that $\Gamma$ can guarantee from $s$, regardless of the strategies chosen by agents outside $\Gamma$.

\begin{definition}%
\label{def:degree2}
Given a model $\MMM$, the \emph{coalitional degree of bias} of coalition $\Gamma$ \wrt outcome $\psi$ is defined as:
\[
    \degree^{\Gamma}_{\BB} (\psi) =
        \sup_{\strpElm_{\Gamma}}\;
        \max_{\substack{s,s' \in S: \\
        s\restriction_{\NB} = s'\restriction_{\NB}}}
    \left|
    \prob^{\strpElm_{\Gamma}}_s(\psi)  - \prob^{\strpElm_{\Gamma}}_{s'}(\psi)
    \right|.
\]
\end{definition}
Intuitively, $\degree^{\Gamma}_{\BB}(\psi)$ is the largest disparity that $\Gamma$ can induce between the probabilities it \emph{guarantees} for $\psi$ at two $\NB$-equivalent states. Each guarantee is evaluated against the worst-case behaviour of the remaining agents at that state, so $\degree^{\Gamma}_{\BB}(\psi)$ measures bias in what $\Gamma$ can secure on its own, rather than in the outcomes that arise under a particular behaviour of the other agents. A value of $0$ means that $\Gamma$ cannot create a gap between its guarantees at $\NB$-equivalent states; a larger value indicates a greater potential for $\Gamma$'s strategic behaviour to produce disparate guarantees across bias-sensitive attributes. In particular, agents outside $\Gamma$ that can drive the guaranteed probabilities to the same extreme value may \emph{mask} a disparity that $\Gamma$ would cause under their actual behaviour (see \Cref{eg:degree2}); such a disparity is recovered by including those agents in the coalition. For $\Gamma = \AG$ no agents remain outside the coalition, and $\degree^{\AG}_{\BB}(\psi) = \sup_{\strpElm} \degree_{\BB}(\psi,\strpElm)$.

We now extend \Cref{eg:degree1} to illustrate how strategic behaviour of the bank-AI can increase the quantified degree of bias.
\begin{example}
    \label{eg:degree2}
    Continue \Cref{eg:degree1}, and write
    $\strpElm = (\strElm_A, \strElm_B^{\alpha}, \strElm_C)$
    for the strategy profile fixed there, where $\strElm_B^{\alpha}$ is the bank-AI's \emph{policy $\alpha$} (mild bias). Under this profile, $\degree_{\BB}(\psi, \strpElm) = 0.25$.
    Suppose now that the bank-AI can strategically switch to \emph{policy $\beta$} (strong bias), replacing $\strElm_B^{\alpha}$ by $\strElm_B^{\beta}$ while the applicant's and regulator's strategies remain unchanged. Specifically,
    \[
        \strElm_B^{\beta}(s^{x,y,0}_{\applied})(\approve) = 0.95, \quad
        \strElm_B^{\beta}(s^{x,y,1}_{\applied})(\approve) = 0.4.
    \]
    Let $\strpElm' = (\strElm_A, \strElm_B^{\beta}, \strElm_C)$. Since $\delta$ routes $\approve$ deterministically to $\approved$, we obtain:
    \[
        \prob^{\strpElm'}_{s^{0,1,0}_{\applied}}(\psi) = 0.95 \times 0.9=0.855,\quad
        \prob^{\strpElm'}_{s^{0,1,1}_{\applied}}(\psi) = 0.4\times 0.8=0.32.
    \]
   Therefore,
    $
        \degree_{\BB} (\psi, \strpElm') =
        \left|
        \prob^{\strpElm'}_{s^{0,1,0}_{\applied}}(\psi) - \prob^{\strpElm'}_{s^{0,1,1}_{\applied}}(\psi)
        \right| = 0.535.
    $
\end{example}
Thus, by changing only its own strategy, the bank-AI increases the profile-level degree of bias from $0.25$ under policy $\alpha$ to $0.535$ under policy $\beta$, while the strategies of the applicant and regulator remain fixed.
This disparity, however, is not visible to the coalitional degree of \Cref{def:degree2} for $\Gamma=\{B\}$: whatever $\strElm_B$ is, the regulator can override every approval and uphold every decline, so the probability of $\F \accepted$ that $B$ can guarantee is $1$ at accepted states and $0$ elsewhere, for both groups alike. Hence $\degree^{\{B\}}_{\BB}(\F \accepted)=0$: the regulator's worst-case behaviour masks the bias that $B$ introduces under $\strElm_C$. Including $C$ in the coalition removes the masking ($\degree^{\{B,C\}}_{\BB}(\F\accepted)=1$).%

The degree $\degree^{\Gamma}_{\BB}(\psi)$ measures the largest disparity between guarantees that $\Gamma$ can induce when it chooses its strategy to \emph{maximise} the disparity.
The dual question is how much bias $\Gamma$ can \emph{prevent} by choosing its strategy defensively, regardless of how the remaining agents behave. This reverses the strategic quantification: $\Gamma$ chooses its strategy to \emph{minimise} the resulting worst-case disparity, after which the remaining agents choose their strategies adversarially.
\begin{definition}%
    \label{def:degree3}
    Given a model $\MMM$, the  \emph{guarded degree of bias} that coalition $\Gamma$ can ensure \wrt outcome $\psi$, against any behaviour of the remaining agents, is defined as:
    \[
        \check{\degree}^{\Gamma}_{\BB}(\psi) = \inf_{\strpElm_\Gamma}\, \max_{\strpElm_{\wf{\Gamma}}}\,
        \max_{\substack{s, s' \in S : \\
        s \restriction_{\NB} = s' \restriction_{\NB}}}
        \left|
        \prob_s^{(\strpElm_{\Gamma}, \strpElm_{\wf{\Gamma}})}(\psi)
        - \prob_{s'}^{(\strpElm_{\Gamma}, \strpElm_{\wf{\Gamma}})}(\psi)
        \right|.
    \]
\end{definition}
Thus, $\check{\degree}^{\Gamma}_{\BB}(\psi) < \theta$ means $\Gamma$ has a strategy that keeps the degree of bias below $\theta$ even under the worst-case behaviour of the remaining agents.
Unlike $\degree^{\Gamma}_{\BB}(\psi)$, which captures the largest disparity that $\Gamma$ can induce between its guarantees, $\check{\degree}^{\Gamma}_{\BB}(\psi)$ is a protective guarantee: it measures the smallest worst-case disparity that $\Gamma$ can enforce.
Note that the two degrees are not exact duals: in \Cref{def:degree2} each state of a pair is evaluated under its own worst case for $\wf\Gamma$, whereas in \Cref{def:degree3} both are evaluated under one joint profile $\strpElm_{\wf\Gamma}$.
The inner optima over $\strpElm_{\wf\Gamma}$ in \Cref{def:degree2,def:degree3} are attained (Lemmas~\ref{lem:best-response}~and~\ref{lem:disp-response}); the outer optimisation over the coalition's strategies is written as a supremum (infimum), as we do not claim that it is attained.

In practice, a coalition may not have unrestricted access to its entire space of memoryless strategies. For example, a bank-AI may be restricted by internal policy to a finite menu of pre-approval lending criteria. To capture such constraints, let $\Gamma \subseteq \AG$ be non-empty and let $\Sigma_{\Gamma}$ be a finite, non-empty set of \emph{admissible strategy profiles} for $\Gamma$. We define the $\Sigma_{\Gamma}$-restricted degrees of bias that $\Gamma$ can cause and guard against, respectively, as follows.

\begin{definition}
    \label{def:degree4}
    Given a model $\MMM$, the  \emph{$\Sigma_{\Gamma}$-restricted degrees of bias} that $\Gamma$ can cause and guard against are:
    \begin{align*}
        \degree^{\Gamma, \Sigma_{\Gamma}}_{\BB}(\psi)
        &= \max_{\strpElm_{\Gamma} \in \Sigma_{\Gamma}}
        \max_{\substack{s,s' \in S: \\
        s \restriction_{\NB} = s' \restriction_{\NB}}}
        \left|
            \prob^{\strpElm_{\Gamma}}_s(\psi)
            -
            \prob^{\strpElm_{\Gamma}}_{s'}(\psi)
        \right| \\
        \check{\degree}^{\Gamma, \Sigma_{\Gamma}}_{\BB}(\psi)
        &= \min_{\strpElm_{\Gamma} \in \Sigma_{\Gamma}}
        \max_{\strpElm_{\wf{\Gamma}}}
        \max_{\substack{s,s' \in S: \\
        s \restriction_{\NB} = s' \restriction_{\NB}}}
        \left|
            \prob^{(\strpElm_{\Gamma}, \strpElm_{\wf{\Gamma}})}_s(\psi)
            -
            \prob^{(\strpElm_{\Gamma},\strpElm_{\wf{\Gamma}})}_{s'}(\psi)
        \right|.
    \end{align*}
\end{definition}

\paragraph{Which pairs are compared.}
The degrees compare \emph{all} $\NB$-equivalent pairs, including states that a given profile never visits. This is intended: in the spirit of individual fairness~\cite{DworkHPRZ12}, the degrees ask how the system would treat cases that differ only in their sensitive attributes, and such a counterpart need not occur on any play. In \Cref{eg:model}, every play visits only one applied state, and if $\mu(0,1,1) = 0$, then $s^{0,1,1}_{\applied}$ is unreachable; yet how the bank-AI would treat such an applicant is exactly what a bias audit asks. Moreover, comparing fewer pairs can only decrease each degree, so an upper bound such as $\degree^{\Gamma}_{\BB}(\psi) \le d$ remains valid for every restriction of the compared pairs. Where only some cases are relevant, the degrees can be \emph{relativised} to a set $S_0 \subseteq S$, \eg the states satisfying a propositional condition $\chi_0$, or those reachable from $s_0$ in the graph of $\GGG$, by taking the maxima in \Cref{def:degree1,def:degree2,def:degree3,def:degree4} over $\NB$-equivalent pairs in $S_0$ only.

\paragraph{Beyond two levels.}
For a general lattice $\LLL$, a level $\ell \in \LLL$ selects the attributes that may vary: $s \equiv_\ell s'$ iff $V(s)$ and $V(s')$ agree on every $q \in \AP$ except those with $\bot < \eta(q) \le \ell$. The degrees $\degree_{\ell}$ at level $\ell$ are \Cref{def:degree1,def:degree2,def:degree3,def:degree4} with $\equiv_\ell$ in place of $\NB$-equivalence. For the two-level lattice, $\equiv_{\BB}$ is $\NB$-equivalence (hence the subscript $\BB$ in $\degree_{\BB}$), and if $\ell \le \ell'$, then $\equiv_\ell \subseteq \equiv_{\ell'}$, so each degree at level $\ell$ is at most the corresponding degree at level $\ell'$. For instance, with $\LLL = 2^{\{g,e\}}$ ordered by inclusion and propositions for gender and ethnicity labelled $\{g\}$ and $\{e\}$, respectively, $\degree_{\{g\}}$ compares only states that agree on ethnicity and thus isolates gender bias, while $\degree_{\{g,e\}}$ also compares states differing in both attributes, capturing intersectional disparities.
Relativisation and general lattices change only the finite set of compared pairs; hence all results of \Cref{sec:veri} carry over unchanged (with $S_0$ and $\ell$ as parameters of the degree operators).

\paragraph{Memoryless strategies.}
The restriction to memoryless strategies is a modelling choice. Under a memoryless strategy, all plays that reach a state receive the same decision distribution there, whatever their history, so a strategy is a fixed decision rule, and the disparity it induces between $\NB$-equivalent states is what a bias audit examines. With history-dependent strategies, this link is lost: plays from two distinct states $s, s'$ have disjoint histories, so a coalition could act independently on the plays from $s$ and from $s'$, even after both reach states that no longer record the sensitive attribute, and for $\DB$, a pair would then compare the best guarantee at one state with the worst at the other. Memory that matters for a decision can still be modelled by encoding a finite-memory structure in the states, with its own bias labels. For the remaining agents, the restriction is harmless where guarantees are concerned: once $\strpElm_\Gamma$ is fixed, memoryless deterministic responses of $\wf\Gamma$ are optimal even among history-dependent ones, as for reachability in MDPs~\cite{BaierKatoen08} (cf.~Lemma~\ref{lem:best-response}). Memoryless strategies are also standard in strategic logics~\cite{Schobbens04,BelardinelliJMM23}, and they make strategy profiles finite vectors of reals, on which the reduction of \Cref{sec:veri} rests.

%% file: 3-logic.tex
\section{The Quantitative Bias Logic}
\label{sec:logic}
This section introduces \qbatl, a logical framework for quantitatively reasoning about bias in our game model.
\begin{definition}[\qbatl syntax]
\label{def:batl}
The syntax of \qbatl includes three classes of formulae:
\emph{state formulae} $\varphi$, \emph{path formulae} $\psi$, and \emph{propositional conditions} $\chi$:
\begin{eqnarray*}
\varphi & ::= & q \mid \neg \varphi  \mid \varphi \land \varphi \mid \naww{\Gamma} \P_{\bowtie p} [\psi] \mid \naww{\Gamma} \DB_{\bowtie d} [\psi] \mid \\
&& \naww{\Gamma} \GDB_{\bowtie d} [\psi] \mid \naww{\Gamma} \DB_{\bowtie d}^{\Sigma_\Gamma} [\psi] \mid \naww{\Gamma} \GDB_{\bowtie d}^{\Sigma_\Gamma} [\psi] \\
\chi & ::= & \true \mid q \mid \neg \chi \mid \chi \land \chi \\
\psi & ::= & \X \chi \mid (\chi \U \chi) \mid (\chi \R \chi)
\end{eqnarray*}
where $q \in \AP$, $\bowtie \in \set{\ge,\leq, >, <}$, $p,d \in \mathbb{Q}$, $\Gamma \subseteq \AG$ (non-empty in the degree operators), and $\Sigma_\Gamma$ is a finite, non-empty set of admissible strategy profiles for $\Gamma$ with rational probabilities, given explicitly as part of the input.
\end{definition}
As usual, $\false := \neg\true$, $\F\, \chi := (\true \U \chi)$ (\emph{eventually}), and $\G\, \chi := \false \R \chi$ (\emph{always}) are standard derived operators.
The formulae $\naww{\Gamma}\P_{\bowtie p}[\psi]$, $\naww{\Gamma}\DB_{\bowtie d}[\psi]$, and $\naww{\Gamma}\GDB_{\bowtie d}[\psi]$ express, respectively, that $\Gamma$ can ensure $\psi$ meets probability bound $\bowtie p$, that $\Gamma$ can cause bias degree $\bowtie d$ \wrt $\psi$, and that $\Gamma$ can guarantee this degree against all behaviours of the remaining agents.
The restricted operators $\naww{\Gamma}\DB^{\Sigma_\Gamma}_{\bowtie d}[\psi]$ and $\naww{\Gamma}\GDB^{\Sigma_\Gamma}_{\bowtie d}[\psi]$ impose the same requirements with $\Gamma$ restricted to $\Sigma_\Gamma$.
In particular, the degree of bias of a fixed profile $\strpElm$ (\Cref{def:degree1}) is expressed by $\naww{\AG}\DB^{\{\strpElm\}}_{\bowtie d}[\psi]$: with $\Gamma=\AG$ no agents remain outside the coalition, so $\degree^{\AG,\{\strpElm\}}_{\BB}(\psi) = \degree_{\BB}(\psi,\strpElm)$.
Path formulae $\psi$ apply temporal operators only to propositional conditions $\chi$, so quantitative operators cannot be nested inside path formulae. State formulae may still be freely negated and conjoined. %

\begin{definition}[\qbatl semantics]
\label{def:semantics}
The satisfaction relation $\models$ for a model $\MMM$, state $s \in S$, and \qbatl formulae is defined as follows.

For $s\in S$, $\MMM,s\models\varphi$ means that $s$ satisfies $\varphi$ (Boolean connectives are omitted as standard):
\begin{itemize}[leftmargin=*]
\item $\MMM,s \models q$ iff $q \in V(s)$.

\item $\MMM,s \models \naww{\Gamma} \P_{\bowtie p} [\psi]$ iff there exists $\strpElm_{\Gamma}$ such that
\[
    \begin{cases}
    \prob^{\strpElm_{\Gamma}}_s(\Pi_\psi) \bowtie p & \text{if } \bowtie \in \set{\ge,>},\\
    \overline{\prob}^{\strpElm_{\Gamma}}_s(\Pi_\psi) \bowtie p & \text{if } \bowtie \in \set{\le,<},
    \end{cases}
\]
where $\Pi_\psi = \{\pi \in \RUN{s}{\GGG} \mid \pi \models \psi\}$.

\item $\MMM,s \models \naww{\Gamma} \DB_{\bowtie d} [\psi]$ iff $\degree^{\Gamma}_{\BB} (\psi) \bowtie d$, where $\degree^{\Gamma}_{\BB}(\psi)$ is as in \Cref{def:degree2}.

\item $\MMM,s \models \naww{\Gamma} \GDB_{\bowtie d} [\psi]$ iff $\check{\degree}^{\Gamma}_{\BB} (\psi) \bowtie d$, where $\check{\degree}^{\Gamma}_{\BB}(\psi)$ is as in \Cref{def:degree3}.

\item $\MMM,s \models \naww{\Gamma} \DB_{\bowtie d}^{\Sigma_\Gamma} [\psi]$ iff $\degree^{\Gamma, \Sigma_\Gamma}_{\BB} (\psi) \bowtie d$, where $\degree^{\Gamma,\Sigma_\Gamma}_{\BB}(\psi)$ is as in \Cref{def:degree4}.

\item $\MMM,s \models \naww{\Gamma} \GDB_{\bowtie d}^{\Sigma_\Gamma} [\psi]$ iff $\check{\degree}^{\Gamma, \Sigma_\Gamma}_{\BB} (\psi) \bowtie d$, where $\check{\degree}^{\Gamma,\Sigma_\Gamma}_{\BB}(\psi)$ is as in \Cref{def:degree4}.

\end{itemize}
For $\pi \in \RUN{s}{\GGG}$, $\MMM,\pi \models \psi$ means that $\pi$ satisfies $\psi$:
\begin{itemize}[leftmargin=*]
\item $\MMM,\pi \models \X \chi$ iff $\pi_{\mathsf s}(1) \models \chi$.

\item $\MMM,\pi \models \chi_1 \U \chi_2$ iff there exists $i \ge 0$ such that $\pi_{\mathsf s}(i) \models \chi_2$ and $\pi_{\mathsf s}(j) \models \chi_1$ for all $j < i$.

\item $\MMM,\pi \models \chi_1 \R \chi_2$ iff for every $i \ge 0$, if $\pi_\mathsf{s}(j) \not\models \chi_1$ for all $0 \le j < i$, then $\pi_\mathsf{s}(i) \models \chi_2$.

\end{itemize}
\end{definition}
Unlike that of $\P$, the truth of $\DB$, $\GDB$ and their restricted variants does not depend on $s$: degrees of bias are global properties of $\MMM$, defined over all pairs of $\NB$-equivalent states, so such formulae hold either at every state or at none. This is by design: the degrees serve as system-level audit measures, and their strategic content lies in the quantification over the strategies of $\Gamma$ and $\wf\Gamma$, which separates the bias that $\Gamma$ can cause ($\DB$) from the bias it can guard against ($\GDB$).
A \emph{local} reading is also possible: restricting the maxima in \Cref{def:degree1,def:degree2,def:degree3,def:degree4} to pairs $(s,s')$ whose first component is the evaluation state $s$ gives degrees that depend on $s$, \eg
\[
    \degree^{\Gamma}_{\BB}(\psi)(s) = \sup_{\strpElm_\Gamma} \max_{s' \in S:\, s'\restriction_\NB = s\restriction_\NB} \left| \prob^{\strpElm_\Gamma}_s(\psi) - \prob^{\strpElm_\Gamma}_{s'}(\psi) \right|,
\]
so local degree operators can be combined with $\P$ at the same state. For $\DB$, the global degree is the maximum of the local ones, since maxima commute with the supremum over $\strpElm_\Gamma$. Again only the set of compared pairs changes, so the results of \Cref{sec:veri} carry over.
\begin{example}
    \label{eg:logic}
    In the scenario of \Cref{eg:model}, consider the following formulae. The $\P$-formulae are evaluated at a state $s^{x,y,z}_{\applied}$ after submission, so only the bank-AI's and regulator's choices remain relevant; the degree formulae are global.
    \begin{itemize}[leftmargin=*]

        \item $\naww{\{B\}} \P_{\ge 0.9} [\F\, \accepted]$ is false: the regulator can override every approval and uphold every decline, so the application is rejected whatever the bank-AI does.

        \item $\naww{\{B,C\}} \P_{\ge 0.9} [\F\, \accepted]$ is true: choosing $\strElm_B(\approve)=1$ and $\strElm_C(\accept)=1$ guarantees acceptance with probability $1$.

        \item $\naww{\{B\}}\DB_{\le 0.05}[\F\,\approved]$ is false: neither $A$ nor $C$ can act at this stage, so the bank-AI can approve non-minority applicants with probability $1$ and minority applicants with probability $0$, giving $\degree^{\{B\}}_{\BB}(\F\,\approved)=1$.

        \item $\naww{\{A,C\}}\GDB_{\le 0.05}[\F\,\accepted]$ is true: the regulator can play $\accept$ after approval and $\override$ after decline, ensuring acceptance regardless of the bank-AI's decision or group membership. Hence $\check{\degree}^{\{A,C\}}_{\BB}(\F\,\accepted)=0$.

    \end{itemize}
    Restricting the available strategies can produce intermediate values:
    \begin{itemize}[leftmargin=*]
        \item  Consider $\naww{\{B\}} \DB_{\le 0.2}^{\Sigma_B} [\F\, \approved]$, with $\Sigma_B=\{\strElm_B^{\alpha}, \strElm_B^{\gamma}\}$, where $\strElm_B^{\alpha}$ is the policy of \Cref{eg:degree1} and
        \[
            \strElm_B^{\gamma}(s^{x,y,0}_{\applied})(\approve) = 0.8, \quad
            \strElm_B^{\gamma}(s^{x,y,1}_{\applied})(\approve) = 0.6.
        \]
        At the applied states, $A$ and $C$ are forced to $\idle$ and $\approve$ leads deterministically to $\approved$, so both policies induce disparity $0.2$. Hence
        \[
            \degree^{\{B\}, \Sigma_B}_{\BB} (\F\, \approved) = \max \{ 0.2, 0.2\} = 0.2.
        \]
        Thus, restricting the bank-AI to $\Sigma_B$ excludes the unrestricted value~$1$.

        \item Now let $\Sigma_{\{A,C\}}$ contain a single profile in which the applicant always applies and the regulator plays $\strElm_C^{\ast}$ with
        \[
            \strElm_C^{\ast}(s^{x,y,z}_{\approved})(\accept) = 0.9, \quad
            \strElm_C^{\ast}(s^{x,y,z}_{\declined})(\override) = 0.7.
        \]
        For the restricted formula $\naww{\{A,C\}} \GDB_{\le 0.2}^{\Sigma_{\set{A,C}}} [\F\, \accepted]$, write $p_z = \strElm_B(s^{x,y,z}_{\applied})(\approve)$ for the bank-AI's approval probability for group value $z$. Then the probability of eventual acceptance is
        \[
            \prob^{(\strpElm_{\{A,C\}}, \strElm_B)}_{s^{x,y,z}_{\applied}} (\F\, \accepted) = 0.9 p_z + 0.7 (1-p_z) = 0.7 + 0.2 p_z.
        \]
        So the disparity is
        \[
            \left| (0.7+0.2p_0)-(0.7+0.2p_1) \right| = 0.2 |p_0 - p_1| \le 0.2.
        \]
        The bound is attained by choosing $p_0=1$ and $p_1=0$, giving
        \[
            \check{\degree}^{\{A,C\}, \Sigma_{\set{A,C}}}_{\BB}(\F\,\accepted) = 0.2,
        \]
        so the restricted formula is true.
    \end{itemize}
\end{example}

%% file: 4-verification.tex
\section{Model Checking \qbatl}
\label{sec:veri}

Given a bias-aware stochastic model $\MMM$, a state $s \in S$, and a \qbatl formula $\varphi$, the \emph{model-checking problem} asks to decide whether $\MMM, s \models \varphi$.
\Cref{sec:responses} shows that, once the coalition's strategy is fixed, the remaining agents have optimal responses, which can be taken to be deterministic (Lemmas~\ref{lem:best-response} and~\ref{lem:disp-response}); hence the inner optima in the degrees of bias are attained and can be named by first-order variables. \Cref{sec:translation} translates each \qbatl formula into a sentence of the first-order theory of the reals (\Cref{def:translation}) and proves the translation correct (Theorem~\ref{thm:cor}), which yields decidability (Corollary~\ref{cor:dec}). \Cref{sec:procedure} presents the resulting procedure as pseudocode, and \Cref{sec:complexity} bounds its cost (Theorem~\ref{thm:complexity}) and identifies sharper bounds for fixed and restricted strategies (Proposition~\ref{prop:tractable}).
\subsection{Optimal Responses}
\label{sec:responses}
\begin{lemma}[Best responses]
\label{lem:best-response}
Fix $\Gamma \subseteq \AG$, a memoryless profile $\strpElm_\Gamma$, a state $s$, and a path formula $\psi$. Then $\min_{\strpElm_{\wf\Gamma}} \prob_s^{(\strpElm_\Gamma,\strpElm_{\wf\Gamma})}(\psi)$ and $\max_{\strpElm_{\wf\Gamma}} \prob_s^{(\strpElm_\Gamma,\strpElm_{\wf\Gamma})}(\psi)$ exist and are attained by memoryless deterministic profiles of $\wf\Gamma$.
\end{lemma}
\begin{proof}
Fixing $\strpElm_\Gamma$ turns $\GGG$ into a Markov decision process whose actions at each state $u$ are the joint actions $\prod_{i \in \wf\Gamma} d(i,u)$ of $\wf\Gamma$, with transition probabilities obtained from $\delta$ by averaging over $\strpElm_\Gamma(u)$. Every memoryless profile of $\wf\Gamma$ induces a memoryless randomised policy of this MDP. $\X\chi$ is a one-step objective; after making the states in $\sem{\chi_2} \cup \sem{\neg\chi_1}$ absorbing, $\chi_1 \U \chi_2$ is reachability of $\sem{\chi_2}$; and $\prob(\chi_1 \R \chi_2) = 1 - \prob(\neg\chi_1 \U \neg\chi_2)$. Minimal and maximal reachability probabilities of a finite MDP are attained by memoryless deterministic policies~\cite{BaierKatoen08}. Such a policy selects one joint action per state, \ie one action per agent of $\wf\Gamma$ per state, and is therefore itself a memoryless deterministic profile of $\wf\Gamma$.
\end{proof}

Lemma~\ref{lem:best-response} covers the guaranteed probability at a single state, as used by $\P$ and $\DB$. For $\GDB$, the remaining agents choose \emph{one} profile that is evaluated at both states of a pair, and they maximise the \emph{difference} of two probabilities. This is not a single reachability objective, so the classical MDP results do not apply directly: a profile that is good for one state of the pair may be bad for the other. The following lemma shows that deterministic responses nevertheless suffice. The key observation is that changing one agent's distribution at one state $u$ affects the probabilities at $s$ and $s'$ only through the probability at $u$, in an affine way.

\begin{lemma}[Disparity best responses]
\label{lem:disp-response}
Fix $\Gamma$, $\strpElm_\Gamma$, $\psi$, and states $s, s'$. Then $\max_{\strpElm_{\wf\Gamma}} \big|\prob_s^{(\strpElm_\Gamma,\strpElm_{\wf\Gamma})}(\psi) - \prob_{s'}^{(\strpElm_\Gamma,\strpElm_{\wf\Gamma})}(\psi)\big|$ exists and is attained by a memoryless deterministic profile of $\wf\Gamma$.
\end{lemma}
\begin{proof}
As in Lemma~\ref{lem:best-response}, it suffices to consider reachability of a target set $T$ (for $\X \chi$ the probabilities depend only on the distributions at $s$ and $s'$, and the vertex argument applies directly). Fix all components of a profile except the distribution $x \in \dist(d(i,u))$ of one agent $i \in \wf\Gamma$ at one state $u \notin T$ (at states in $T$, the probability is $1$ whatever $x$ is), and write $\prob_v$ for the probability of reaching $T$ from a state $v$. Decomposing paths at their first visit to $u$ gives $\prob_s = A_s + B_s \cdot \prob_u$, where $A_s, B_s$ do not depend on $x$ (for $s = u$, $A_s = 0$ and $B_s = 1$). Moreover, $\prob_u = \sum_a x_a r_a / \sum_a x_a (1-q_a)$, where, when $i$ plays $a$ at $u$, $r_a$ is the probability of reaching $T$ before returning to $u$, and $q_a$ the probability of returning to $u$ before reaching $T$; where the denominator vanishes, so does the numerator, and $\prob_u = 0$. This ratio of linear functions is monotone along every segment of the simplex, so its maximum and minimum are attained at vertices. Since $\prob_s - \prob_{s'} = (A_s - A_{s'}) + (B_s - B_{s'})\prob_u$ is affine in $\prob_u$, both $\prob_s - \prob_{s'}$ and $\prob_{s'} - \prob_s$ are maximised at a deterministic choice of $i$ at $u$. Applying this to each of the finitely many pairs $(i,u)$ in turn transforms any profile into a deterministic one with at least the same disparity. As there are finitely many deterministic profiles, the best one attains the maximum.
\end{proof}

\subsection{Translation to the First-Order Theory of the Reals}
\label{sec:translation}
\paragraph{Overview of the translation.}
The reduction rests on two observations. First, a memoryless profile is a finite vector of reals, one per agent, state and enabled action, so quantification over strategies becomes quantification over real variables. Second, since temporal operators apply only to propositional conditions, the probability of $\psi$ under a profile is either a polynomial in these variables ($\X$), or the least or greatest solution of a linear system whose coefficients are such polynomials ($\U$, $\R$). Each operator then becomes a fixed quantifier pattern over the variables of $\Gamma$ and $\wf\Gamma$: $\exists\strpElm_\Gamma\forall\strpElm_{\wf\Gamma}$ for $\P$; for $\DB$, auxiliary variables $w_s$ for the probability guaranteed at each state $s$; and for $\GDB$, auxiliary variables $z_{s,s'}$ for the worst-case disparity of each pair.

\begin{definition}[Translation to a first-order sentence]
\label{def:translation}
Fix $\MMM$. For every agent $i \in \AG$, state $s \in S$, and enabled action $a \in d(i,s)$, introduce a real variable $x_{i,s,a}$ satisfying
$x_{i,s,a} \ge 0$, $\sum_{a \in d(i,s)} x_{i,s,a} = 1$.
Thus, a satisfying assignment to these finitely many variables is exactly a memoryless strategy profile $\strpElm$.

For such an assignment, the induced transition probability is
\[
    t_{\strpElm}(s)(s') = \sum_{\jact \in \prod_{i\in\AG} d(i,s)} \delta(s, \jact)(s') \prod_{i \in \AG} x_{i,s,\jact_i}.
\]
Hence every entry of the induced transition matrix is a polynomial of degree at most $|\AG|$ with rational coefficients.

For each state formula $\varphi$ and state $s$, we construct a first-order formula $\Phi_\varphi(s)$ over the reals. Atomic propositions and Boolean connectives are translated directly. Since path formulae contain only propositional operands, their temporal targets are represented by truth sets independent of the strategy variables.

For $\naww {\Gamma} \P_{\bowtie p} [\X \chi]$, let $\sem{\chi} = \set{s' \in S \mid s' \models \chi}$. Under a fixed strategy profile, the probability of satisfying $\X \chi$ from $s$ is
\[
    \sum_{s' \in \sem{\chi}} t_{\strpElm}(s)(s'),
\]
a polynomial in the strategy variables at $s$. Thus $\Phi_\varphi(s)$ expresses that $\Gamma$ has a strategy such that, against every strategy of $\wf{\Gamma}$, this polynomial satisfies the comparison with $p$. By Lemma~\ref{lem:best-response}, for $\bowtie \in \set{\ge,>}$ this is equivalent to comparing the \emph{minimum} over $\strpElm_{\wf\Gamma}$ with $p$, and for $\bowtie \in \set{\le,<}$ to comparing the \emph{maximum}, as required by \Cref{def:semantics}.

For $\naww{\Gamma} \P_{\bowtie p} [\chi_1 \U \chi_2]$ and $\naww{\Gamma} \P_{\bowtie p} [\chi_1 \R \chi_2]$, introduce auxiliary variables $y_s$ for the corresponding path probabilities. For a fixed strategy profile, these form the least, respectively greatest, solution in $[0,1]^S$ of the standard linear systems induced by the transition matrix and the truth sets of $\chi_1,\chi_2$. Since the coefficients are polynomial in the strategy variables, the least/greatest-solution conditions are expressible in first-order logic by requiring the designated solution to be pointwise below, respectively above, every other solution.
Here the strategy variables of all states are involved, and the quantifier alternation over $\Gamma$ and $\wf{\Gamma}$ is as in the $\X$ case.

For $\naww{\Gamma}\DB_{\bowtie d}[\psi]$, \Cref{def:degree2} evaluates each state of a pair under the probability guaranteed by $\strpElm_\Gamma$, \ie with its own minimisation over $\wf\Gamma$. For each state $s$ we therefore introduce a variable $w_s$ constrained to equal $\min_{\strpElm_{\wf\Gamma}}\prob^{(\strpElm_\Gamma,\strpElm_{\wf\Gamma})}_s(\psi)$, as a function of the free variables of $\strpElm_\Gamma$: every profile of $\wf\Gamma$ yields at least $w_s$, and some profile yields exactly $w_s$ (Lemma~\ref{lem:best-response}). For $\naww{\Gamma}\GDB_{\bowtie d}[\psi]$, \Cref{def:degree3} evaluates both states under one joint profile, and we introduce a variable $z_{s,s'}$ constrained to equal the maximal disparity over profiles of $\wf\Gamma$ (Lemma~\ref{lem:disp-response}). In both cases, the maximum over $\NB$-equivalent pairs becomes a finite disjunction or conjunction of comparisons with $d$, and the outer supremum (infimum) over $\strpElm_\Gamma$ becomes one quantifier block over $\strpElm_\Gamma$, preceded by a quantifier over a tolerance $\varepsilon > 0$ where the optimum need not be attained; \eg $\sup_{\strpElm_\Gamma} F \ge d$ is expressed as $\forall \varepsilon > 0.\, \exists \strpElm_\Gamma.\, F > d - \varepsilon$. Since the degrees of bias do not depend on $s$, $\Phi_\varphi(s)$ is the same sentence for every state.

For the restricted operators, quantification over $\Gamma$ is replaced by a finite conjunction or disjunction over $\strpElm_\Gamma \in \Sigma_\Gamma$, with each concrete strategy substituting constants for its variables.
\end{definition}

\begin{example}
\label{eg:translation}
Consider $\naww{\{B\}}\DB_{\le 0.05}[\F\,\approved]$ in \Cref{eg:model}. For $z \in \{0,1\}$, let $t_z = s^{0,1,z}_{\applied}$, the $\NB$-equivalent states of \Cref{eg:equv-state}, and $p_z = x_{B,t_z,\approve}$. At $t_z$, the agents $A$ and $C$ can only idle, $\approve$ leads to a state satisfying $\approved$, and $\decline$ to a declined state from which no such state is reachable. Hence the constraints on $w_{t_z}$ force $w_{t_z} = p_z$. Since $\degree^{\{B\}}_{\BB}(\F\,\approved) \le 0.05$ iff every $\strpElm_B$ keeps all pairs within $0.05$, the sentence is universal in the variables of $B$, and its conjunct for the pair $(t_0,t_1)$ requires $\forall p_0, p_1 \in [0,1].\ |p_0 - p_1| \le 0.05$. This fails for $p_0 = 1$, $p_1 = 0$, so the formula is false, as stated in \Cref{eg:logic}.
\end{example}

\begin{theorem}[Correctness]
    \label{thm:cor}
    For every bias-aware stochastic model $\MMM$, every \qbatl formula $\varphi$, and every state $s \in S$:
    \[
        \MMM, s \models \varphi \iff \Phi_\varphi(s).
    \]
\end{theorem}
\begin{proof}
    By structural induction on $\varphi$.
    The atomic, negation, and conjunction cases follow immediately from construction and \Cref{def:semantics}.

    For $\naww{\Gamma}\P_{\bowtie p}[\X \chi]$, the constructed formula existentially quantifies over $\Gamma$'s strategy variables and universally quantifies over those of $\wf{\Gamma}$. By construction, the resulting polynomial is exactly the probability of reaching a $\chi$-state in one step. Hence the first-order formula holds precisely when there is $\strpElm_\Gamma$ such that \[\prob_s^{(\strpElm_{\Gamma}, \strpElm_{\wf{\Gamma}})} (\{\pi \mid \pi_{\mathsf{s}}(1) \models \chi\}) \bowtie p\]
    for every $\strpElm_{\wf\Gamma}$. Since the minimum and maximum over $\strpElm_{\wf\Gamma}$ are attained (Lemma~\ref{lem:best-response}), this holds iff the minimum (for $\bowtie \in \set{\ge,>}$), respectively the maximum (for $\bowtie \in \set{\le,<}$), satisfies $\bowtie p$, which is the semantic clause for $\P$.

    For $\U$ and $\R$, let $\Theta(\vec x, \vec y)$ be the least-, respectively greatest-solution condition, whose free variables are the strategy variables $\vec x$ and the probability variables $\vec y$. For every assignment to $\vec x$ satisfying the simplex constraints, $t_{\strpElm}$ is a stochastic matrix, and by standard Markov-chain theory~\cite{BaierKatoen08} $\Theta(\vec x, \cdot)$ holds for exactly one $\vec y$, namely the vector of probabilities of $\chi_1 \U \chi_2$ (respectively $\chi_1 \R \chi_2$) under that profile. Thus $\Theta$ defines these probabilities uniformly as functions of $\vec x$, and $\exists \vec y$ and $\forall \vec y$ are interchangeable in front of it. Placing the strategy quantifiers outside $\Theta$, in the order of the semantic clause, therefore gives the required coalition probability.

    For $\DB$, the constraints on $w_s$ state that every profile of $\wf\Gamma$ gives probability at least $w_s$, and that some profile $\strpElm^*_{\wf\Gamma}$ gives exactly $w_s$. Both conjuncts have the variables of $\strpElm_\Gamma$ free and lie within the scope of the coalition quantifier, so the witness $\strpElm^*_{\wf\Gamma}$ may depend on $\strpElm_\Gamma$; it exists by Lemma~\ref{lem:best-response}. Hence $w_s = \prob^{\strpElm_\Gamma}_s(\psi)$ as a function of $\strpElm_\Gamma$, and each pair contributes a comparison of $|\prob^{\strpElm_\Gamma}_s(\psi) - \prob^{\strpElm_\Gamma}_{s'}(\psi)|$ with $d$.
    For $\GDB$, by Lemma~\ref{lem:disp-response} the maximum over $\strpElm_{\wf\Gamma}$ is attained, so the witness required in the constraints on $z_{s,s'}$ exists (again chosen after, and depending on, $\strpElm_\Gamma$) and $z_{s,s'}$ equals the inner maximum of \Cref{def:degree3}.

    For both operators, the maximum over pairs becomes a finite disjunction or conjunction, and the outer quantifier patterns are equivalent to comparing the supremum (for $\DB$), respectively infimum (for $\GDB$), over $\strpElm_\Gamma$ with $d$; \eg $\sup_{\strpElm_\Gamma} F \ge d$ iff for every $\varepsilon > 0$ some $\strpElm_\Gamma$ has $F > d - \varepsilon$. The restricted cases are identical, except that the optimum over the finite set $\Sigma_\Gamma$ is attained and is replaced by a finite disjunction or conjunction.

    Thus $\Phi_\varphi(s)$ holds exactly when $\MMM,s \models \varphi$.
\end{proof}

\begin{corollary}
    \label{cor:dec}
    The \qbatl model-checking problem is decidable.
\end{corollary}
\begin{proof}
    By Theorem~\ref{thm:cor}, $\MMM, s \models \varphi$ iff $\Phi_\varphi(s)$ holds. The latter is a sentence in the first-order theory of the reals involving finitely many polynomial equalities and inequalities. Hence it is decidable by the decision procedure for the first-order theory of the reals~\cite{BasuPollackRoy06}.
\end{proof}

\subsection{A Model-Checking Procedure}
\label{sec:procedure}
The proofs of Theorem~\ref{thm:cor} and Corollary~\ref{cor:dec} yield a decision procedure: translate the formula into a first-order sentence, then eliminate its quantifiers. We now make the translation of \Cref{def:translation} explicit as pseudocode. The procedure is primarily a decidability device and may be computationally expensive in practice; its cost is analysed in Theorem~\ref{thm:complexity} below.

\paragraph{Top level.}
Algorithm~\ref{alg:mc} translates $\varphi$ at $s$ into a closed sentence and decides it by quantifier elimination over the reals. Algorithm~\ref{alg:translate} follows the structure of $\varphi$: atomic propositions are evaluated directly, Boolean connectives are kept, and each quantitative operator is passed to a dedicated routine. For the complexity bound of Theorem~\ref{thm:complexity}, the sentences produced for distinct maximal quantitative subformulae are decided separately rather than prenexed together; Algorithm~\ref{alg:mc} may equivalently evaluate each of them first and combine the resulting truth values.

\paragraph{Strategies and path probabilities.}
Algorithm~\ref{alg:simplex} states that the variables $x_{i,s,a}$ of a set of agents form a memoryless profile, \ie the simplex constraints of \Cref{def:translation}. Algorithm~\ref{alg:probterm} represents the probability of a path formula at a state by a real-valued term $T$ together with a constraint $\Theta$ over auxiliary variables $\vec y$: for $\X\chi$, $T$ is a polynomial in the strategy variables and no auxiliary variables are needed; for $\U$ and $\R$, $T$ is the variable $y_s$ and $\Theta$ states that $\vec y$ is the least, respectively greatest, solution of the corresponding linear system. Fresh auxiliary variables are introduced for each call and quantified within the corresponding translation.

\paragraph{The probabilistic operator.}
Algorithm~\ref{alg:transp} implements the case $\naww{\Gamma}\P_{\bowtie p}[\psi]$ of \Cref{def:translation}: an existential block over the variables of $\Gamma$ followed by a universal block over those of $\wf\Gamma$, which by Lemma~\ref{lem:best-response} compares the minimum (for $\bowtie \in \{\ge,>\}$), respectively maximum (for $\bowtie \in \{\le,<\}$), over $\wf\Gamma$ with $p$.

\paragraph{Degree-of-bias operators.}
Two routines name the inner optima of the degrees by fresh variables, as functions of the still-free variables of $\Gamma$. Algorithm~\ref{alg:guarterm} introduces the variable $w_s$ of \Cref{def:translation} for the probability guaranteed at $s$, used by $\DB$: every profile of $\wf\Gamma$ yields at least $w_s$, and some profile yields exactly $w_s$, which exists by Lemma~\ref{lem:best-response}. Algorithm~\ref{alg:maxcomp} introduces the variable $z_{s,s'}$ for the maximal disparity over one joint profile of $\wf\Gamma$, used by $\GDB$, whose witness exists by Lemma~\ref{lem:disp-response}. Algorithm~\ref{alg:transdegree} combines them: its inner function compares the maximum over $\NB$-equivalent pairs with a bound, as a finite disjunction or conjunction; the outer part then either ranges over the finite set $\Sigma_\Gamma$, where the optimum is attained, or quantifies over the variables of $\Gamma$, with a tolerance $\varepsilon$ where the supremum (for $\DB$) or infimum (for $\GDB$) need not be attained.
In Algorithm~\ref{alg:transdegree}, the flag \emph{guarded} selects the guarded degree $\GDB$.

\paragraph{Correctness.}
Algorithm~\ref{alg:translate} computes exactly the sentence $\Phi_\varphi(s)$ of \Cref{def:translation}; hence correctness and termination of Algorithm~\ref{alg:mc} follow from Theorem~\ref{thm:cor} and Corollary~\ref{cor:dec}.

\input{alg-mc}

\paragraph{A practical bottom-up procedure.}
A more \emph{practical} implementation could compute the satisfaction sets $\{s\in S \mid \MMM,s \models \varphi'\}$ of the subformulae $\varphi'$ of $\varphi$ bottom-up, as in ATL and its probabilistic extensions~\cite{AlurHK02,ChenL07}. For fixed strategy profiles, $\P$ formulae reduce to induced transition probabilities, while $\U$ and $\R$ are characterised by probabilistic least and greatest fixpoints. Strategic quantifiers then require optimisation over memoryless strategy simplices. The $\DB$ and $\GDB$ operators require a global comparison over all pairs of states agreeing on their neutral information.
We do not use this bottom-up procedure for the complexity result. Since $\GGG$ is concurrent and \Cref{def:strategy} requires independently randomised strategies, the resulting one-step optimisation is generally a two-team game without joint correlation. To our knowledge, whether this optimisation admits comparably efficient algorithms in the concurrent setting is open. We therefore make no soundness or completeness claim for this practical procedure.

\FloatBarrier
\subsection{Complexity}
\label{sec:complexity}

\begin{theorem}
    \label{thm:complexity}
    The \qbatl model-checking problem is in \exptime.
\end{theorem}
\begin{proof}
Since temporal operators apply only to propositional conditions, $\varphi$ is a Boolean combination of atomic propositions and at most $|\varphi|$ quantitative subformulae $\naww{\Gamma}Q[\psi]$, where $Q$ is one of $\P_{\bowtie p}$, $\DB_{\bowtie d}$, $\GDB_{\bowtie d}$ or their restricted variants, none of which occurs inside another. By Theorem~\ref{thm:cor}, $\MMM,s \models \naww{\Gamma}Q[\psi]$ iff the \emph{closed} sentence $\Phi_{\naww{\Gamma}Q[\psi]}(s)$ holds. We decide each such sentence separately and combine the resulting truth values; the translations of distinct subformulae are never prenexed together.

Fix one quantitative subformula.
Its translation uses polynomially many copies of the strategy variables ($O(|\AG|\,|S|\,|\ACT|)$ each) and of the probability variables ($|S|$ each), at most one per state or pair of $\NB$-equivalent states and per element of $\Sigma_\Gamma$, so the number $n$ of variables is polynomial in $|\MMM|$ and $|\varphi|$.
The cost of deciding it depends on $n$, the number $m$ of polynomials, their degree $D$ and the number $\omega$ of quantifier blocks; we bound each in turn.
The number $m$ of polynomials is polynomial: the maximum over $\NB$-equivalent pairs contributes at most $|S|^2$ disjuncts (or conjuncts), and a restricted operator one copy per element of $\Sigma_\Gamma$. Their degree is at most $D = |\AG|+1$, since a transition probability is a product of one strategy variable per agent, multiplied by one probability variable in the linear systems; all coefficients are rationals from the input. The number of quantifier blocks is constant: the least- or greatest-solution condition (\emph{every} other solution lies above, respectively below) adds one trailing universal block, giving the prefixes
\[
    \exists\strpElm_\Gamma\,\forall\strpElm_{\wf\Gamma}\,\exists\vec y\,\forall\vec y' \qquad \text{for } \P;
\]
\[\forall\varepsilon\,\exists(\strpElm_\Gamma,w)\,\forall(\strpElm_{\wf\Gamma},\vec y')\,\exists\vec y\,\forall\vec y'' \qquad \text{for } \DB;\ \text{and}
\]
\[
    \forall\strpElm_\Gamma\,\exists(z,\strpElm_{\wf\Gamma},\vec y)\,\forall(\strpElm'_{\wf\Gamma},\vec y')\,\exists\vec y''\,\forall\vec y''' \qquad \text{for } \GDB
\]
up to the symmetric cases and the restricted operators, which drop the coalition block. A leading $\varepsilon$-quantifier adds at most one further block, so every such sentence has at most $\omega=7$ quantifier blocks, independently of $\MMM$ and $|\varphi|$.

A sentence with $\omega$ blocks of $k_1,\dots,k_\omega$ variables and $m$ polynomials of degree at most $D$ can be decided using $(m D)^{\prod_i O(k_i)}$ arithmetic operations on numbers of bit size polynomial in the same quantity~\cite{BasuPollackRoy06,Renegar92}. Since $\omega \le 7$ and $k_i \le n$, the exponent is at most $O(n)^7$, polynomial in the input, so each sentence is decided in singly exponential time. There are at most $|\varphi|$ such sentences, and combining their truth values takes polynomial time. Therefore \qbatl model checking is in \exptime.
\end{proof}

The general bound can be sharpened when strategies are fixed or restricted to an explicit finite set, since Lemmas~\ref{lem:best-response}~and~\ref{lem:disp-response} then reduce the remaining optimisation to classical Markov chain and MDP analysis. We call $\MMM$ \emph{turn-based} if at every state at most one agent has more than one enabled action. Conversely, even on turn-based models, the $\P$ operator is at least as hard as solving simple stochastic games, whose membership in \ptime is a long-standing open problem.

\begin{proposition}[Complexity of special cases] %
\label{prop:tractable}
Assume that the given profiles ($\strpElm$ and those in $\Sigma_\Gamma$) have rational probabilities. Then, in the size of the explicit model and the formula:
\begin{enumerate}%
    \item for a fixed profile $\strpElm$, $\degree_{\BB}(\psi,\strpElm)$ is computable in \ptime; %
    \item model checking $\naww{\Gamma}\DB^{\Sigma_\Gamma}_{\bowtie d}[\psi]$ is in \ptime;
    \item model checking $\naww{\Gamma}\GDB^{\Sigma_\Gamma}_{\bowtie d}[\psi]$ is in $\mathrm{coNP}$ for $\bowtie \in \set{\le,<}$ and in $\mathrm{NP}$ for $\bowtie \in \set{\ge,>}$;
    \item on turn-based models, deciding $\naww{\Gamma}\P_{> p}[\chi_1 \U \chi_2]$ is at least as hard as deciding the value of simple stochastic games, which is in $\mathrm{NP} \cap \mathrm{coNP}$ and not known to be in \textsc{PTime}~\cite{Condon92}.
\end{enumerate}
\end{proposition}
\begin{proof}
(1) Standard Markov chain analysis of $M_{\strpElm}$~\cite{BaierKatoen08}, followed by a maximum over at most $|S|^2$ pairs.

(2) For each $\strpElm_\Gamma \in \Sigma_\Gamma$, fixing $\strpElm_\Gamma$ yields an MDP of polynomial size for $\wf\Gamma$. By Lemma~\ref{lem:best-response}, $\prob^{\strpElm_\Gamma}_s(\psi)$ is its minimal reachability probability, computable for all $s$ by linear programming~\cite{BaierKatoen08}. Computing the maximal disparity over pairs for each of the $|\Sigma_\Gamma|$ profiles, taking the maximum, and comparing it with $d$ takes polynomial time.

(3) By Lemma~\ref{lem:disp-response}, $\check{\degree}^{\Gamma,\Sigma_\Gamma}_{\BB}(\psi) = \min_{\strpElm_\Gamma \in \Sigma_\Gamma} \max_{\tau} \max_{s,s'} |\prob^{(\strpElm_\Gamma,\tau)}_s(\psi) - \prob^{(\strpElm_\Gamma,\tau)}_{s'}(\psi)|$, where $\tau$ ranges over memoryless deterministic profiles of $\wf\Gamma$. For $\bowtie \in \set{\ge,>}$, the formula holds iff for every $\strpElm_\Gamma \in \Sigma_\Gamma$ there are $\tau$ and an $\NB$-equivalent pair whose disparity satisfies $\bowtie d$. A certificate lists one such $\tau$ and pair per element of $\Sigma_\Gamma$; it has polynomial size and is checked by solving Markov chains as in (1), so the problem is in $\mathrm{NP}$. For $\bowtie \in \set{\le,<}$, the formula fails iff for every $\strpElm_\Gamma \in \Sigma_\Gamma$ some $\tau$ and pair violate $\bowtie d$; the same kind of certificate places its complement in $\mathrm{NP}$.

(4) Given a simple stochastic game, let agent $\mathit{Max}$ control the maximiser's vertices and agent $\mathit{Min}$ the minimiser's, with $d$ assigning $\set{\idle}$ to the agent not in control; model random vertices by $\delta$, and label the target vertex with a proposition $\mathit{goal}$. In such games both players have optimal memoryless deterministic strategies~\cite{Condon92}, and by Lemma~\ref{lem:best-response} the minimiser's best response to a memoryless maximiser strategy is memoryless deterministic. Hence $\naww{\{\mathit{Max}\}}\P_{> p}[\true \U \mathit{goal}]$ holds at the initial vertex iff the value of the game exceeds $p$.
\end{proof}

\begin{example}
\label{eg:tractable}
The values $0.25$ and $0.535$ in \Cref{eg:degree1,eg:degree2} are instances of Proposition~\ref{prop:tractable}(1): each probability is read off the Markov chain $M_{\strpElm}$ by solving a linear system. For $\naww{\{B\}}\DB^{\Sigma_B}_{\le 0.2}[\F\,\approved]$ with $\Sigma_B = \{\strElm^\alpha_B, \strElm^\gamma_B\}$ (\Cref{eg:logic}), Proposition~\ref{prop:tractable}(2) replaces the first-order sentence for the unrestricted $\DB$ by one MDP analysis per policy, here two. For $\naww{\{A,C\}}\GDB^{\Sigma_{\{A,C\}}}_{\le 0.2}[\F\,\accepted]$, by Lemma~\ref{lem:disp-response} it suffices to consider deterministic responses of the bank-AI, \ie $p_0, p_1 \in \{0,1\}$; the response $p_0 = 1$, $p_1 = 0$ certifies, as in Proposition~\ref{prop:tractable}(3), that disparity $0.2$ is attained, and no deterministic response exceeds it.
\end{example}

%% file: alg-mc.tex
\begin{algorithm}[tbp]
\caption{Model checking \qbatl: \textsc{MC}($\MMM,s,\varphi$)}
\begin{algorithmic}[1]
\State $\Phi\gets\textsc{Translate}(\MMM,s,\varphi)$
\Comment{closed sentence in the first-order theory of the reals}
\State \textbf{return} $\textsc{QE}(\Phi)$
\Comment{quantifier elimination over real closed fields, \eg cylindrical algebraic decomposition}
\end{algorithmic}
\label{alg:mc}
\end{algorithm}

\begin{algorithm}[tbp]
\caption{\textsc{Translate}($\MMM,s,\varphi$): \Cref{def:translation}}
\begin{algorithmic}[1]
\State \textbf{match} $\varphi$:
\State \hspace{1em}\textbf{case} $q\in\AP$:
\State \hspace{2em}\textbf{return} $\true$ if $q\in V(s)$, else $\false$
\State \hspace{1em}\textbf{case} $\neg\varphi_1$:
\State \hspace{2em}\textbf{return} $\neg\, \textsc{Translate}(\MMM,s,\varphi_1)$
\State \hspace{1em}\textbf{case} $\varphi_1\land\varphi_2$:
\State \hspace{2em}\textbf{return}
$\textsc{Translate}(\MMM,s,\varphi_1)\land
\textsc{Translate}(\MMM,s,\varphi_2)$
\State \hspace{1em}\textbf{case} $\naww{\Gamma}\P_{\bowtie p}[\psi]$:
\State \hspace{2em}\textbf{return}
$\textsc{TransP}(\Gamma,s,\psi,\bowtie,p)$
\State \hspace{1em}\textbf{case} $\naww{\Gamma}\DB_{\bowtie d}[\psi]$:
\State \hspace{2em}\textbf{return}
$\textsc{TransDegree}(\Gamma,\psi,\bowtie,d,\textbf{false},\textsf{none})$
\State \hspace{1em}\textbf{case} $\naww{\Gamma}\GDB_{\bowtie d}[\psi]$:
\State \hspace{2em}\textbf{return}
$\textsc{TransDegree}(\Gamma,\psi,\bowtie,d,\textbf{true},\textsf{none})$
\State \hspace{1em}\textbf{case} $\naww{\Gamma}\DB_{\bowtie d}^{\Sigma_\Gamma}[\psi]$:
\State \hspace{2em}\textbf{return}
$\textsc{TransDegree}(\Gamma,\psi,\bowtie,d,\textbf{false},\Sigma_\Gamma)$
\State \hspace{1em}\textbf{case} $\naww{\Gamma}\GDB_{\bowtie d}^{\Sigma_\Gamma}[\psi]$:
\State \hspace{2em}\textbf{return}
$\textsc{TransDegree}(\Gamma,\psi,\bowtie,d,\textbf{true},\Sigma_\Gamma)$
\end{algorithmic}
\label{alg:translate}
\end{algorithm}

\begin{algorithm}[tbp]
\caption{\textsc{Simplex}($\Delta$)}
\begin{algorithmic}[1]
\State \textbf{return} $\displaystyle\bigwedge_{i \in \Delta} \bigwedge_{s \in S} \Big( \bigwedge_{a \in d(i,s)} x_{i,s,a} \ge 0 \ \wedge\ \sum_{a \in d(i,s)} x_{i,s,a} = 1 \Big)$ \Comment{simplex constraints for $\strpElm_\Delta$, \Cref{def:translation}}
\end{algorithmic}
\label{alg:simplex}
\end{algorithm}

\begin{algorithm}[tbp]
\caption{\textsc{ProbTerm}($s, \psi$)}
\begin{algorithmic}[1]
\State \textbf{match} $\psi$:
\State \hspace{1em} \textbf{case} $\X \chi$:
    \State \hspace{2em} \textbf{return} $(T,\Theta,\vec y) = \Big(\displaystyle\sum_{s' \in \sem{\chi}} t_{\strpElm}(s)(s'),\ \true,\ ()\Big)$ \Comment{$T$ is a polynomial in the free strategy variables; no auxiliary variables needed}
\State \hspace{1em} \textbf{case} $\chi_1 \U \chi_2$:
    \State \hspace{2em} introduce auxiliary variables $\vec y = (y_{s'})_{s' \in S}$
    \State \hspace{2em} \textbf{return} $(T,\Theta,\vec y) = \big(y_s,\ \Theta_{\text{least}},\ \vec y\big)$, where $\Theta_{\text{least}}$ states that $\vec y$ is the \emph{least} solution in $[0,1]^S$ of the standard linear system for $\chi_1 \U \chi_2$ induced by $t_{\strpElm}$
\State \hspace{1em} \textbf{case} $\chi_1 \R \chi_2$:
    \State \hspace{2em} as above, with $\Theta_{\text{greatest}}$ constraining $\vec y$ to be the \emph{greatest} solution of the corresponding system
\end{algorithmic}
\label{alg:probterm}
\end{algorithm}

\begin{algorithm}[tbp]
\caption{\textsc{TransP}($\Gamma, s, \psi, \bowtie, p$)}
\begin{algorithmic}[1]
\State $(T,\Theta,\vec y) \gets \textsc{ProbTerm}(s,\psi)$
\State \textbf{return} $\exists \strpElm_{\Gamma}.\ \textsc{Simplex}(\Gamma) \wedge \forall \strpElm_{\wf{\Gamma}}.\ \textsc{Simplex}(\wf{\Gamma}) \rightarrow \exists \vec y.\ \big(\Theta \wedge (T \bowtie p)\big)$
\end{algorithmic}
\label{alg:transp}
\end{algorithm}

\begin{algorithm}[tbp]
\caption{\textsc{GuarTerm}($\Gamma, s, \psi$)}
\begin{algorithmic}[1]
\State $(T,\Theta,\vec y) \gets \textsc{ProbTerm}(s,\psi)$
\State introduce a fresh variable $w$, constrained by
\begin{align*}
    \Omega \ :=&\ \forall \strpElm_{\wf\Gamma}.\ \big(\textsc{Simplex}(\wf\Gamma) \rightarrow \exists\vec y.\ (\Theta \wedge T \ge w)\big) \\
    & \wedge\ \exists \strpElm_{\wf\Gamma}.\ \big(\textsc{Simplex}(\wf\Gamma) \wedge \exists\vec y.\ (\Theta \wedge T = w)\big)
\end{align*}
\Comment{$w = \min_{\strpElm_{\wf\Gamma}} \prob_s^{(\strpElm_\Gamma,\strpElm_{\wf\Gamma})}(\psi)$, as a function of the still-free $\strpElm_\Gamma$ (Lemma~\ref{lem:best-response})}
\State \textbf{return} $(w,\Omega)$
\end{algorithmic}
\label{alg:guarterm}
\end{algorithm}

\begin{algorithm}[tbp]
\caption{\textsc{MaxComp}($\Gamma, s, s', \psi$)}
\begin{algorithmic}[1]
\State $(T_s,\Theta_s,\vec y_s) \gets \textsc{ProbTerm}(s,\psi)$; \quad $(T_{s'},\Theta_{s'},\vec y_{s'}) \gets \textsc{ProbTerm}(s',\psi)$
\State $D \gets |T_s - T_{s'}|$ \Comment{an expression in the free strategy variables and $\vec y_s, \vec y_{s'}$}
\State introduce a fresh variable $z$, constrained by
\begin{align*}
    \Xi \ :=&\ \exists \strpElm_{\wf\Gamma}.\exists \vec y_s.\exists \vec y_{s'}.\ \Big(\textsc{Simplex}(\wf\Gamma) \wedge \Theta_s \wedge \Theta_{s'} \wedge D = z\Big) \\
    & \wedge\ \forall \strpElm'_{\wf\Gamma}.\ \Big(\textsc{Simplex}(\wf\Gamma)[\strpElm'_{\wf\Gamma}] \rightarrow \exists \vec y'_s.\exists \vec y'_{s'}.\\
    & \qquad \big(\Theta_s[\strpElm'_{\wf\Gamma},\vec y'_s] \wedge \Theta_{s'}[\strpElm'_{\wf\Gamma},\vec y'_{s'}] \wedge D[\strpElm'_{\wf\Gamma},\vec y'_s,\vec y'_{s'}] \le z\big)\Big)
\end{align*}
\Comment{$z = \max_{\strpElm_{\wf\Gamma}} |\prob_s^{(\strpElm_\Gamma,\strpElm_{\wf\Gamma})}(\psi) - \prob_{s'}^{(\strpElm_\Gamma,\strpElm_{\wf\Gamma})}(\psi)|$, as a function of the still-free $\strpElm_\Gamma$}
\State \textbf{return} $(z,\Xi)$
\end{algorithmic}
\label{alg:maxcomp}
\end{algorithm}

\begin{algorithm}[tbp]
\caption{\textsc{TransDegree}($\Gamma, \psi, \bowtie, d, \mathit{guarded}, \Sigma_\Gamma$)}
\begin{algorithmic}[1]
\State $\mathrm{Pairs} \gets \{(s,s') \in S \times S \mid s \restriction_{\NB} = s' \restriction_{\NB}\}$
\Function{Body}{$\bowtie', d'$} \Comment{$\max_{s,s'}(\cdots) \bowtie' d'$; $\strpElm_\Gamma$ free}
    \For{each $(s,s') \in \mathrm{Pairs}$}
        \If{\emph{guarded}} \Comment{$\GDB$: one joint profile of $\wf\Gamma$}
            \State $(z,\Xi) \gets \textsc{MaxComp}(\Gamma,s,s',\psi)$
            \State $D_{s,s'} \gets \exists z.\ (\Xi \wedge z \bowtie' d')$
        \Else \Comment{$\DB$: separate guarantees}
            \State $(w,\Omega) \gets \textsc{GuarTerm}(\Gamma,s,\psi)$
            \State $(w',\Omega') \gets \textsc{GuarTerm}(\Gamma,s',\psi)$
            \State $D_{s,s'} \gets \exists w.\exists w'.\ (\Omega \wedge \Omega' \wedge |w - w'| \bowtie' d')$
        \EndIf
    \EndFor
    \If{$\bowtie' \in \{\ge,>\}$}
        \State \textbf{return} $\bigvee_{(s,s') \in \mathrm{Pairs}} D_{s,s'}$
    \Else
        \State \textbf{return} $\bigwedge_{(s,s') \in \mathrm{Pairs}} D_{s,s'}$
    \EndIf
\EndFunction
\If{$\Sigma_\Gamma \neq \textsf{none}$} \Comment{finite, hence attained}
    \If{\emph{guarded} $\ \mathrm{xor}\ \bowtie \in \{\ge,>\}$}
        \State \textbf{return} $\bigvee_{\strpElm_\Gamma \in \Sigma_\Gamma} \textsc{Body}(\bowtie,d)[\strpElm_\Gamma]$
    \Else
        \State \textbf{return} $\bigwedge_{\strpElm_\Gamma \in \Sigma_\Gamma} \textsc{Body}(\bowtie,d)[\strpElm_\Gamma]$
    \EndIf
\EndIf
\State \Comment{$\sup$ ($\DB$) or $\inf$ ($\GDB$) over $\strpElm_\Gamma$, possibly not attained}
\State \textbf{match} $(\mathit{guarded}, \bowtie)$:
\State \hspace{1em}$(\textbf{false},>)$: \textbf{return} $\exists\strpElm_\Gamma.\ \textsc{Simplex}(\Gamma) \wedge \textsc{Body}(>,d)$
\State \hspace{1em}$(\textbf{false},\ge)$: \textbf{return} $\forall\varepsilon>0.\ \exists\strpElm_\Gamma.\ \textsc{Simplex}(\Gamma) \wedge \textsc{Body}(>,d-\varepsilon)$
\State \hspace{1em}$(\textbf{false},\le)$: \textbf{return} $\forall\strpElm_\Gamma.\ \textsc{Simplex}(\Gamma) \rightarrow \textsc{Body}(\le,d)$
\State \hspace{1em}$(\textbf{false},<)$: \textbf{return} $\exists\varepsilon>0.\ \forall\strpElm_\Gamma.\ \textsc{Simplex}(\Gamma) \rightarrow \textsc{Body}(\le,d-\varepsilon)$
\State \hspace{1em}$(\textbf{true},<)$: \textbf{return} $\exists\strpElm_\Gamma.\ \textsc{Simplex}(\Gamma) \wedge \textsc{Body}(<,d)$
\State \hspace{1em}$(\textbf{true},\le)$: \textbf{return} $\forall\varepsilon>0.\ \exists\strpElm_\Gamma.\ \textsc{Simplex}(\Gamma) \wedge \textsc{Body}(<,d+\varepsilon)$
\State \hspace{1em}$(\textbf{true},\ge)$: \textbf{return} $\forall\strpElm_\Gamma.\ \textsc{Simplex}(\Gamma) \rightarrow \textsc{Body}(\ge,d)$
\State \hspace{1em}$(\textbf{true},>)$: \textbf{return} $\exists\varepsilon>0.\ \forall\strpElm_\Gamma.\ \textsc{Simplex}(\Gamma) \rightarrow \textsc{Body}(\ge,d+\varepsilon)$
\end{algorithmic}
\label{alg:transdegree}
\end{algorithm}

%% file: 5-related.tex
\section{Related Work}
\label{sec:related}
Prior work on bias in MASs~\cite{MalvoneMu26,BurnettNS13,AlvimSKV24} studies bias from qualitative, empirical, and behavioural perspectives, including qualitative fairness verification~\cite{MalvoneMu26}, trust and stereotyping in agent interaction~\cite{BurnettNS13}, and opinion dynamics under cognitive bias~\cite{AlvimSKV24}; logical accounts of biased reasoning have also been proposed~\cite{ManganiniP23}. We extend the qualitative framework of~\cite{MalvoneMu26} to stochastic games and quantitative, coalition-dependent degrees of bias.

Our degree-of-bias operators compare the probabilities of an outcome from pairs of related states, and are thus \emph{probabilistic hyperproperties}.
HyperPCTL~\cite{AbrahamB18} expresses such comparisons over Markov chains, and extensions to MDPs~\cite{AbrahamBBD20,DimitrovaFT20} show that model checking is undecidable in general, with decidable cases for restricted scheduler classes~\cite{AbrahamBBD20}.
To our knowledge, \qbatl is the first to combine coalitional strategies in concurrent stochastic games with probabilistic comparisons over $\NB$-equivalent states, optimising the disparity over what a coalition can cause or guard against. $\NB$-equivalence mirrors individual fairness~\cite{DworkHPRZ12}, where similar individuals should be treated similarly, and resembles counterfactual fairness~\cite{KusnerLRS17}, although we compare given states rather than intervening in a causal model. Fairness verifiers for probabilistic programs and classifiers~\cite{AlbarghouthiDDN17,BastaniZS19,GhoshBM21} and fairness evaluation tools for ML models such as BRIO~\cite{Coraglia24} check group-fairness properties of a single decision procedure, without strategic interaction between agents.

\qbatl builds on ATL~\cite{AlurHK02} and probabilistic strategic logics~\cite{ChenL07,HuangSZ12,AminofKMMR19}, which express coalitional ability and, in the probabilistic setting, bounds on the probability of strategic outcomes. These logics, however, do not directly quantify disparities between $\NB$-equivalent states. Among strategic logics, the closest in spirit is ATL$[\mathcal F]$~\cite{FerrandoLMM24}, a quantitative ATL in which atomic propositions take values in $[0,1]$ and a formula evaluates to the best value a coalition can ensure, over deterministic game structures. Our operators are instead defined over stochastic models relative to a neutral/bias-sensitive partition of the propositions, and optimise a \emph{difference} between the probabilities of an outcome at two $\NB$-equivalent states rather than the value of a single formula.

The $\Sigma_\Gamma$-restricted degrees of bias are related to strategic logics that constrain the strategies available to agents, including resource-bounded ATL~\cite{NALR18,CattaFM24}, capacity-constrained strategic reasoning~\cite{BallotMLL24}, and natural strategies of bounded complexity~\cite{JamrogaMM19}. These approaches restrict strategic ability through resource, capacity, or complexity constraints, whereas we restrict a coalition to an explicitly given finite set of admissible strategies. This restriction allows the framework to represent policy menus or other externally prescribed strategy choices while retaining quantitative degree-of-bias measures.

Our results draw on classical results for probabilistic systems~\cite{Vardi85,BaierKatoen08} and on decision procedures for the first-order theory of the reals~\cite{BasuPollackRoy06,Renegar92}, and relate to \rpatl model checking for stochastic games~\cite{KwiatkowskaN0S22,kwiatkowska2021}. In the concurrent case of \rpatl~\cite{kwiatkowska2021}, a coalition acts as a single player that may correlate its members' choices, so each step reduces to a matrix game solvable by linear programming; in \qbatl, the agents of a coalition randomise \emph{independently}, so transition probabilities are multilinear of degree $|\AG|$ in their strategy variables, and we reduce to the first-order theory of the reals instead.

%% file: 6-conclusion.tex
\section{Conclusions and Future Work}
\label{sec:conclusion}
We introduced a quantitative framework for reasoning about bias in MASs with strategic and probabilistic behaviour, based on CSGs and a family of degree-of-bias measures: fixed-profile disparity, the largest disparity a coalition can induce between the probabilities it can guarantee, the smallest worst-case disparity a coalition can guarantee against the other agents, and restricted variants of the latter two. We also introduced \qbatl, a quantitative strategic logic expressing strategic probability and bias degrees, and showed that model checking is decidable via the first-order theory of the reals, with an \exptime upper bound that exploits the restriction of temporal operators to propositional conditions, and better bounds for fixed and restricted strategies.

Several questions remain open. We have not established a matching lower bound, so the exact complexity of \qbatl model checking remains unknown. It is also open whether restricting the model to turn-based games, as in \Cref{eg:model}, gives a tighter bound; by Proposition~\ref{prop:tractable}(4), a polynomial-time algorithm would solve simple stochastic games. Nor have we established whether the practical bottom-up procedure sketched in \Cref{sec:procedure}, which relies on solving one-step games between coalitions restricted to independently randomised strategies, is sound and complete.
We developed the framework for memoryless strategies; history-dependent and bounded-memory strategies require a different notion of comparison, since plays from $\NB$-equivalent states then decouple (\Cref{sec:model}), and remain to be studied. Finally, our measures attribute bias to coalitions as a whole. Decomposing a coalitional degree of bias into the contributions of individual agents or actions, \eg by a Shapley-value-style attribution, could guide auditing and mitigation in practice.